%% file: main.tex
\documentclass[11pt,oneside,a4paper]{article}

\usepackage[T1]{fontenc}
\usepackage{lmodern}
\usepackage[margin=1in]{geometry}
\usepackage{amsmath,amsfonts}
\usepackage{graphicx}
\usepackage[table]{xcolor}
\usepackage{booktabs,array,longtable}
\usepackage{caption}
\usepackage[numbers,sort&compress]{natbib}
\usepackage[hidelinks]{hyperref}
\usepackage{authblk}

\definecolor{gradeA}{HTML}{E4F2E9}
\definecolor{gradeB}{HTML}{F2F7CC}
\definecolor{gradeC}{HTML}{FFF0C2}
\definecolor{gradeD}{HTML}{FFE0CB}
\definecolor{gradeF}{HTML}{FBDCDa}
\newcommand{\graded}[2]{\begingroup\setlength{\fboxsep}{3pt}\colorbox{grade#1}{\ensuremath{#2}}\endgroup}

\title{LLMs can discover symbolic features by looking at the weights of trained neural networks}
\author[1]{Sebastian Wetzel\thanks{Corresponding author: sebastian.wetzel@gmx.net}}

\author[2]{Andreas Athenodorou}

\author[3]{Adam Lantos}

\affil[2]{Computation-based Science and Technology Research Center, The Cyprus Institute, 20 Kavafi Str., Nicosia 2121, Cyprus}%
\affil[3]{University of Cyprus, 1 Panepistimiou Avenue 2109 Aglantzia, Nicosia P.O. Box 20537, 1678 Nicosia, Cyprus.}

\date{\today}

\begin{document}
\maketitle
\begin{abstract}
Artificial neural networks can learn meaningful scientific concepts when trained on scientific data. However, these concepts are encoded in millions of weights that are unreadable through the eyes of humans. In this work, we investigate whether large language models (LLMs) can retrieve such concepts from the weights of trained networks in the form of human-understandable symbolic features. We use GPT~6.1 sol ultra to examine the weights of eight supervised classifiers and twelve unsupervised scalar embedding models, and compare its interpretations with those obtained by human symbolic-gradient analyses. Given only the weights and activation functions between hidden layers, the LLM reconstructs the networks and recovers quantities including classifier decision boundaries, symmetry invariants and conserved quantities. The LLM struggles in cases where the network is trained on data with ambiguous ground truths and when multiple features interplay within the trained neural networks. Our results demonstrate that a language model equipped with numerical tools can recover symbolic features from trained neural network weights, while also highlighting the limits of such an interpretation.
\end{abstract}

\input{sections/introduction}

\begin{figure}[t]
\centering
\includegraphics[width=\textwidth]{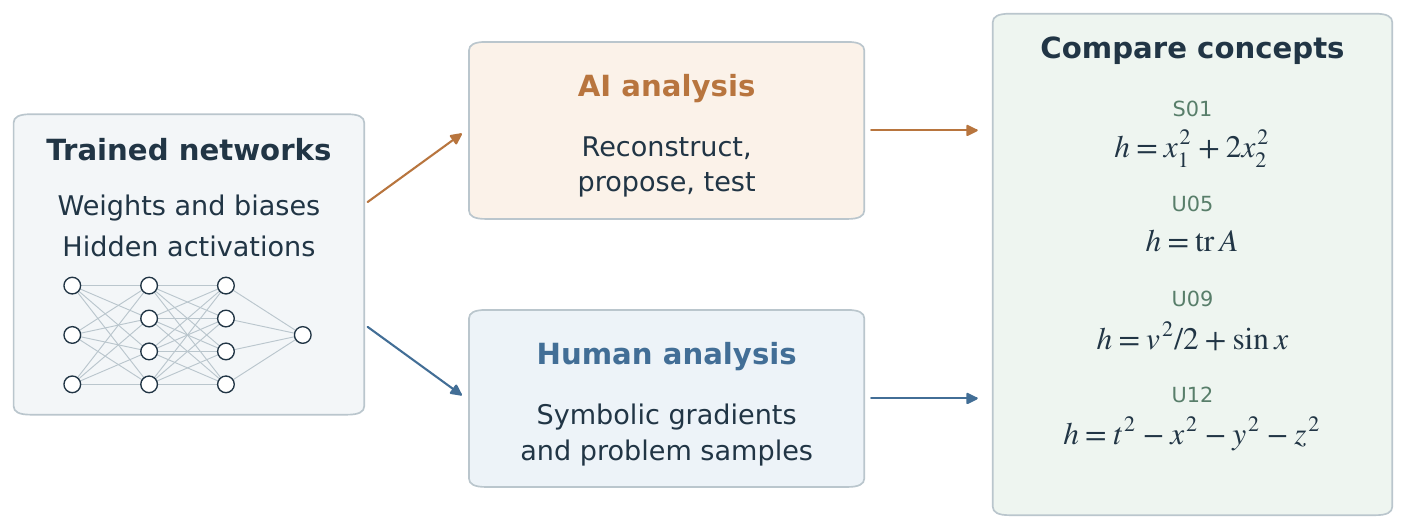}
\caption{In the above figure we provide an illustration of how we attempt to recover scientific concepts from the numerical weights of trained neural networks. The AI analysis starts with the trained network parameters and assumptions about the hidden-layer activation functions. The human symbolic-gradient studies use the trained networks together with samples specific to each problem. Here, $h$ denotes a symbolic feature recovered from the network. The figure shows four representative examples: one from a classifier (S01) and three from embedding models (U05, U09, U12). A human-readable feature may capture the information represented by the network output $f$ through a scalar transformation, such that $f\approx\phi(h)$ over the relevant input space. In contrast, recovering the class boundary of a classifier does not necessarily reveal the full dependence of its output on the inputs. The network shown in the figure is only a schematic representation; the actual architectures are described in Appendix~\ref{app:experiments}.
}
\label{fig:purpose}
\end{figure}

\input{sections/related_work}
\input{sections/methods}

\input{sections/experiments}

\input{sections/discussion}

\input{sections/conclusion}

\paragraph{Data and code availability.}
The supervised classifier code is available at
{\small\url{https://github.com/sjwetzel/PublicSymbolicNNInterpretation}}.
The data-generation and experimental code for the unsupervised embedding models is available at
{\small\url{https://github.com/sjwetzel/PublicSymbolicGradientLatentSpaceInterpretation}}.
Reproducing calculations for the specific networks additionally requires their trained checkpoints and experimental data. The figures are generated from saved measurements without retraining the models.

\paragraph{Use of AI tools.}
The language-model analysis is part of the experimental procedure. Additional AI assistance was used in checking calculations, organizing results, and preparing the manuscript.

\begingroup\footnotesize\raggedright\setlength{\bibsep}{2pt}
\bibliographystyle{unsrtnat}
\bibliography{references}
\endgroup

\clearpage\appendix
\section{Experiments, input variables, and training}
\label{app:experiments}
\begingroup\small
\input{sections/appendix_supervised}
\input{sections/appendix_unsupervised}
\endgroup

\clearpage
\section{Gradient matching for nonmonotonic deformations}
\label{app:B}
\begingroup\small
\input{sections/appendix_B}
\endgroup
\end{document}

%% file: sections/introduction.tex
\section{Introduction}
\label{sec:intro}

In scientific applications, neural networks (NNs) can learn quantities that have a direct connection to the physical or mathematical properties of the system under study~\citep{iten2020physicalconcepts,ha2021,liu2021,wetzel2020siamese,cranmer2020symbolic}. For example, a supervised classifier may learn to distinguish between two classes based on a simple mathematical relation without explicitly revealing that relation~\citep{wetzel2017,wetzelPatelLatent}. Similarly, an unsupervised model may learn to distinguish dynamical states based on their energy or angular momentum~\citep{wetzel2020siamese,ha2021}, or matrices based on their trace or determinant. What is particularly interesting is that these quantities can emerge during training without their actual values being provided to the network~\citep{wetzel2024classifier,wetzel2020siamese,cranmer2020symbolic}. If we could recover these quantities in the form of mathematical expressions, we would be able to better understand what the network has learned and how its predictions relate to the underlying physical or geometric properties of the system. 

One of the main difficulties is that a neural network does not necessarily represent a scientific quantity in the same way that we would express it mathematically. The information may be distributed across several neurons~\citep{hinton1986}, or even when it is captured by a single scalar coordinate, it may appear as a non-linear transformation of the original quantity~\citep{wetzel2020siamese,patel2022rydberg}. Let us consider, for example, an oscillator whose learned representation increases strictly monotonically with its energy. The neural network can identify different energy levels without returning the energy itself. Another simple example is the radius and its square. Although they assign different numerical values to a point, they describe the same level sets. When it comes to interpreting a neural network, we are, therefore, interested not only to find a function that reproduces its numerical output but also to identify the underlying feature that it has learned~\citep{wetzel2024classifier,patel2022rydberg}. These two objectives may lead to mathematical expressions that differ considerably in their complexity.

In this work, we focus on classifiers and embedding models instead of ordinary regression problems, in which the numerical targets already indicate which function we want to reproduce \citep{wetzel2024classifier}. In the problems considered here, the output of a classifier or a latent coordinate may represent a simpler quantity that has undergone an unknown scalar transformation. If we attempt to fit the network outputs directly, we may reproduce this transformation without identifying the quantity under investigation \citep{wetzel2024classifier,wetzelPatelLatent}. For this reason, we encourage the model to examine the neural network more closely. We achieve this by letting the model investigate its underlying weights, effective coordinates, symmetries, and derivatives. We still allow the model to sample the network and fit candidate functions; however, a good numerical fit is not enough to provide a meaningful and human-readable interpretation \citep{lipton2018mythos,wetzelPatelLatent}. 

Through symbolic interpretation, we can express what the network has learned in the form of mathematical equations that we can examine and understand. Existing approaches either search for equations that reproduce the network outputs or compare derivatives to identify the structure of the corresponding level sets \citep{wetzel2024classifier,wetzelPatelLatent}.  In both cases, the way we formulate the problem plays an important role. Thus, we need to determine which variables are relevant, how they can be combined, and over which regions of the input space a candidate equation is expected to hold. Finding a mathematical expression is therefore only part of the interpretation process. Finally, we need to understand how this expression relates to what the trained network actually computes.

Large language models (LLMs) provide another way of approaching this problem~\citep{shojaee2025llmsr,romeraparedes2024funsearch}. We can make use of their mathematical knowledge to propose possible expressions and allow them to execute code to test these expressions \citep{gao2023pal,shojaee2025llmsr}. When given the architecture and weights of a neural network, a large language model can reconstruct the network, evaluate it at different input points, and examine its derivatives. Based on these results, it can modify a proposed equation or reconsider which variables are relevant \citep{merler2024incontext}. In this paper, we investigate whether this approach can be used to recover meaningful symbolic features from the weights of trained neural networks. Access to the weights includes the ability to evaluate the reconstructed computation and generate numerical evidence for a proposed interpretation.

Within the context of this work we investigate twenty neural networks used in scientific classification and latent-space problems. These include eight supervised classification models and twelve unsupervised scalar embedding models, which we denote by "S" and "U" respectively. We perform these investigations using GPT~6.1 sol ultra with access to executable analysis tools. At the initial stage of interpretation, we provide the model with the network parameters and assumptions about the hidden-layer activation functions, but without giving it the original training samples, the target functions, nor the papers in which these networks were previously interpreted. The model is free to generate its own input samples and test mathematical hypotheses against the reconstructed network, and, thus, produce the needed computational evidence to support the equations it proposes.

We subsequently compare the expressions obtained by the model with the symbolic interpretations previously given by humans for the same tasks \citep{wetzel2024classifier,wetzelPatelLatent}. We would like to investigate whether the model identifies the same scientific quantities, whether different mathematical expressions describe the same feature over the relevant input space, and how closely each proposed expression reflects what the trained network has learned. Among the examples we consider are classifier decision boundaries \citep{wetzel2024classifier}, the trace of a matrix, the determinant of matrices with a fixed trace, oscillator energy, angular momentum, and quantities arising from Minkowski geometry \citep{wetzel2020siamese,wetzelPatelLatent}. We also consider cases in which the model provides only a partial interpretation. In some of these cases, the model manages to identify relevant coordinates or mathematical terms, but the proposed expression does not fully capture the dependence of the network output on its inputs.

In Figure~\ref{fig:purpose}, we pictorialize the AI-based and human approaches to interpretation. In addition we show some examples of the recovered features. For each result, we clarify whether the model has identified the underlying feature, approximated the decision boundary, or recovered a complete equation for the network output. We also indicate the extent to which each interpretation is supported by the available evidence.

The article has the following structure.  We first review the related bibliography. We then describe the associated neural networks and the methods used for their interpretation. Next, we present the features recovered by the models and compare them with human results. Finally we move to the discussion and conclusions where we consider the capabilities revealed by these examples, their limitations, and their implications and expansions towards scientific interpretation.

%% file: sections/related_work.tex
\section{Related work}
\label{sec:relatedwork}

This article contributes to the subfield of automated discovery of meaningful equations with artificial intelligence. This is of interest in many areas like chemistry~\citep{Roscher2020,Oviedo2022}, materials science ~\citep{Zhong2022} or physics~\citep{https://doi.org/10.48550/arxiv.2503.23616}, where AI can aid in uncovering new concepts beyond what human scientists alone are capable of discovering.

The most well known strategy for uncovering symbolic relations between input and target variables in regression problems is \emph{symbolic regression}. It is about searching for mathematical expressions that replicate numerical observations with a language consisting of simple mathematical building blocks that we humans understand. Promising approaches employ evolutionary search algorithms \citep{schmidt2009distilling,cranmer2023pysr}. Such algorithms can be enhanced with neural networks to simplify an equation-discovery problem~\citep{udrescu2020aifeynman}. Neural networks can be built with symbolic layers~\citep{martius2016equations,sahoo2018learning}. In addition, there exist symbolic regression strategies~\citep{petersen2021deep,kamienny2022end} that facilitate this search through neural networks. More recently, LLMs have been employed in symbolic regression pipelines via their code generation capabilities to discover equations from data~\citep{romeraparedes2024funsearch,shojaee2025llmsr}.

Sadly, regression problems comprise only a limited fraction of the problems that artificial neural networks are tasked with solving. Symbolic regression strategies cannot directly be employed to interpret arbitrary neurons in artificial neural networks because of representations that are shared among multiple neurons, neurons that are shared among multiple features and the deformation of features within neural networks. Understanding meaningful scientific quantities in learned representations requires either human intervention or advanced tools to deal with the above problems. Such approaches led to early successes in interpreting neural networks that learn concepts in astrophysics~\citep{cranmer2020symbolic}, quantum physics and coordinate systems~\citep{iten2020physicalconcepts}, and conserved quantities and symmetry invariants~\citep{wetzel2020siamese,liu2021}.

In this paper, the baseline method tasked with interpreting artificial neural networks is \emph{symbolic gradients}, a method that has been developed to overcome the deformation problem of learned scalar representations. Symbolic gradient interpretation has been applied to supervised classifiers~\citep{wetzel2024classifier} to uncover equations describing decision boundaries. The latent-space version of this framework~\citep{wetzelPatelLatent} addresses the related problem of interpreting scalar representations deep within neural networks, which has been applied to interpret networks that encode quantities like symmetry invariants or conserved quantities. A thorough explanation can be found in section~\ref{sec:human-methods}.

In our work, we employ LLMs to uncover the learned features in symbolic form from the weights of a trained neural network. Before LLMs were available, scientists have trained neural networks to understand the weights of other neural networks. In this spirit, it is possible to uncover Boolean functions and low-order polynomials~\citep{bartelt2020xrai}. Subsequently, LLMs have been used to generate natural-language explanations of neurons and sparse-autoencoder features~\citep{bills2023neurons,paulo2025autointerpret}. A recent report~\citep{takehi2026weightspace} describes that in addition to interpreting features from neural network weights, LLMs can even edit weights to improve their predictions.

%% file: sections/methods.tex
\section{Methods}
\label{sec:method}

\begin{figure}[tbp]
\centering
\includegraphics[width=\textwidth]{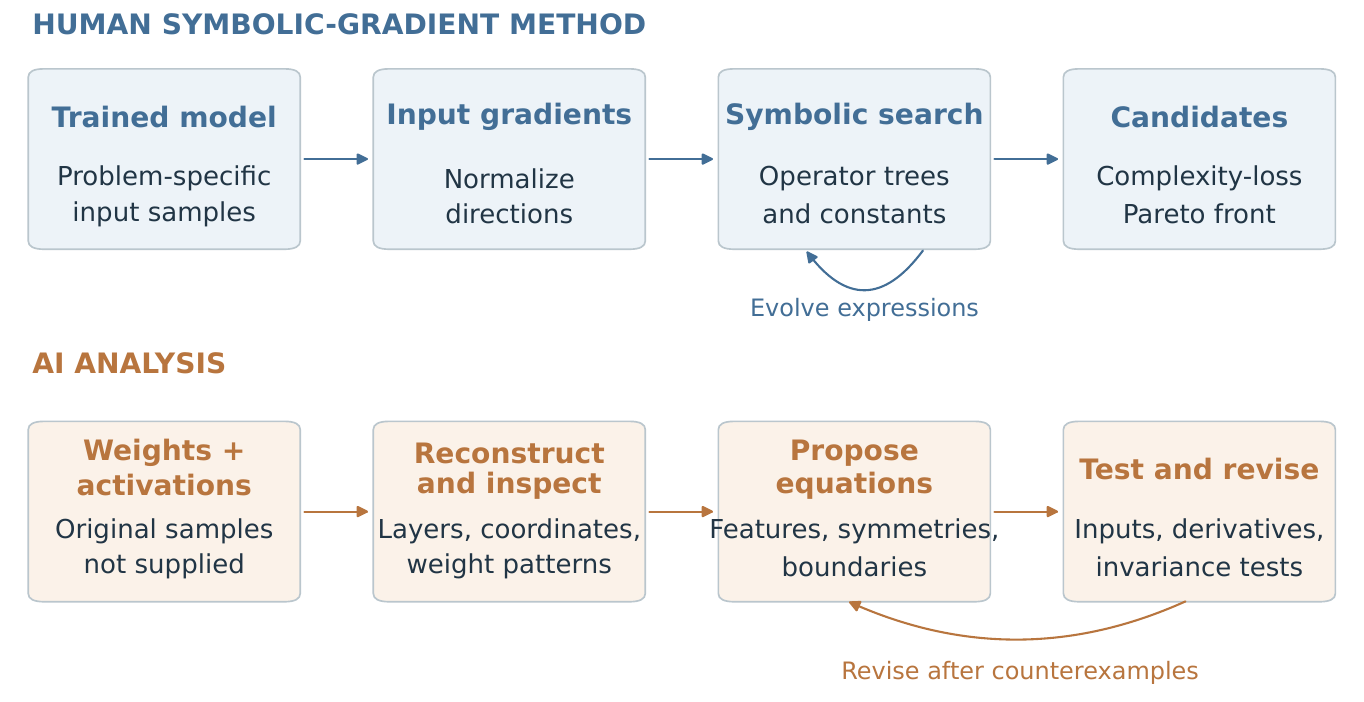}
\caption{Human and AI pipelines. The human method aligns input gradients through symbolic search, leading to candidate expressions of different complexities and losses, forming the final complexity-loss Pareto front. The LLM reconstructs the trained model from its weights and activation functions, proposes equations and tests them using derivatives, invariance relations and inputs it chose itself. The loops correspond to symbolic search (human) and hypothesis revision (LLM).}
\label{fig:strategies}
\end{figure}

The two interpretation approaches are compared in Figure~\ref{fig:strategies}. The human one follows a symbolic search to arrive at a symbolic expression whose gradients with respect to the inputs agree in direction with those of the interpreted neuron of the trained
model, on sampled inputs. The AI procedure, carried out by an LLM, takes the trained model's weights and infers candidate equations that reflect what the model has learned. It does so by reconstructing the model's forward pass and designing numerical experiments to test them. The aim of the two approaches is to recover the information encoded by the network, up to an unknown scalar transformation between the neuron's output and the human-readable feature. First, we describe the human symbolic-gradient method and then explain the LLM approach. The final subsection gives the criteria used to compare the results.

\input{sections/human_methods}
\input{sections/ai_methods}

\subsection{Comparison of the recovered interpretations}
\label{sec:comparison-methods}

We compare the mathematical quantities identified by the human and LLM analyses and investigate whether they agree with the ground truth on the relevant input domain. At the same time, we distinguish different kinds of recovery. An expression might identify a scientific quantity or invariant, describe a decision boundary, constitute an approximation in a subdomain, or explain a mechanism from within the network. While each of these can be useful, evidence for one does not automatically establish another. Therefore, in the full comparison tables, we state the recovery scope of each result alongside its corresponding equation.

Checks concerning gradient directions were used by the LLM in both supervised and unsupervised experiments, such as for the ellipse and exponential-difference candidates in S01 and S04, and for the oscillator with sinusoidal potential in U09. The LLM used such tests to assess proposed equations on test inputs of its choice. Even though they are related to the normalized-gradient matching of the symbolic-gradient method ~\citep{wetzel2024classifier,wetzelPatelLatent}, it should be stressed that the LLM did not use the symbolic-gradient method itself.

%% file: sections/human_methods.tex
\subsection{Human interpretation with symbolic gradients}
\label{sec:human-methods}

The human method seeks simple mathematical expressions for the neuron's encoded information instead of a symbolic expression that reproduces its numerical output ~\citep{wetzel2024classifier,wetzelPatelLatent}. This is because a familiar quantity can be represented in the network through an unfamiliar, non-linear transformation. Directly fitting the neuron's output would need to reproduce this transformation along with the underlying quantity, which could obscure an otherwise simple expression for it. Hence, instead of fitting the output, the human method combines the trained model, the input samples from the relevant experiment and the gradients of the interpreted neuron in a symbolic regression. For the supervised classifiers S01-S08, the interpreted neuron is the pre-sigmoid logit instead of the post-sigmoid output. For the unsupervised embedding models U01-U12, it is the scalar output of the shared Siamese subnetwork.

Let $f:\mathcal{D}\subseteq\mathbb{R}^d\rightarrow\mathbb{R}$ denote this neuron as a function of the $d$-dimensional input and let $h$ denote a candidate symbolic expression. Then, ideally,
\begin{equation}
f(x)=\phi\bigl(h(x)\bigr),
\end{equation}
where $\phi$ is the unknown scalar transformation, called the deformation, which is taken to be continuously differentiable and invertible, with a differentiable inverse, on the range of values taken by $h$. Under these assumptions both $f$ and $h$ carry the same information. Functions related in this way form an equivalence class representing the same concept ~\cite{wetzel2024classifier}. The symbolic interpretation searches for an expression which sits at the intersection between this equivalence class and the set of human-readable expressions. Using the chain rule,
\begin{equation}
\nabla f(x)=\phi'\bigl(h(x)\bigr)\,\nabla h(x).
\label{eq:chainrule}
\end{equation}
Whenever the two gradients are non-zero, they are parallel and normalizing them removes the
unknown factor $|\phi'|$, thus leaving only the direction up to a sign.
If the sign is identical for all inputs, it can be absorbed into the candidate via $h\to -h$.
Therefore, it is sufficient to match gradients with the same orientation.
This only provides a necessary condition, as agreement on finitely many inputs does not prove by
itself that $f$ and $h$ are related by a deformation everywhere on $\mathcal{D}$.

For $N$ samples $\{x_i\}_{i=1}^{N}$, the normalized gradients of the network, which are obtained by automatic differentiation, and the normalized gradients of a candidate expression are
\begin{equation}
G_i=\frac{\nabla f(x_i)}{\lVert\nabla f(x_i)\rVert_2+\varepsilon},\qquad
H_i(h)=\frac{\nabla h(x_i)}{\lVert\nabla h(x_i)\rVert_2}.
\end{equation}
The human analyses of the S models use no regularization ($\varepsilon=0$), while for the U models they use $\varepsilon=10^{-5}$.
The candidate directions $H_i$ are computed through the symbolic search, which minimizes the following mean squared error:
\begin{equation}
L_{\text{human}}(h)=\frac{1}{Nd}\sum_{i=1}^{N}\sum_{j=1}^{d}\bigl[H_{ij}(h)-G_{ij}\bigr]^2 .
\label{eq:human-gradient-loss}
\end{equation}
It should be noted that this loss averages over both input samples and their coordinates, and it thus equals $1/d$ times the mean squared distance between $G_i$ and $H_i$. The human approach uses this orientation-sensitive MSE for all experiments. The symbolic searches therefore look for candidates in the fixed-sign class, i.e., candidates related to $f$ by a deformation whose derivative $\phi'$ has the same sign at every input. Appendix~\ref{app:B} discusses the more general case in which the relative orientation of $G_i$ and $H_i$ may change from one input to another.

Candidate expressions are represented as trees whose leaves are original input variables or constants. The internal nodes of the trees are mathematical operators, which for the classifiers include arithmetic operations, sine and the exponential, while for the embedding models they also include the square, power and the square root. More operators can be used, but the present human analyses are restricted to the aforementioned ones. These trees are mutated and recombined using an evolutionary algorithm, and numerical optimization fits their constants. Any expression whose derivatives cannot be evaluated is discarded. The search is constrained by a complexity penalty and a maximum tree size, and simplification removes redundant expressions. To implement the full procedure, we used \texttt{SymbolicRegression.jl}, the backend associated with PySR~\citep{cranmer2023pysr}.

The result is not a single formula, but a set of candidate expressions which form a complexity-loss Pareto front, which is inspected by the human analyses. Typically, the selection prioritizes simpler expressions at which the loss drops substantially. Once final candidates are selected, they are compared with the scientific problem. The initial choice of operators in the search, as well as the sampled input domain, influences
what can be recovered. The classifier study~\cite{wetzel2024classifier} also compares this procedure with symbolic classification using a hinge loss. The scalar computed by the network might not be identified even in cases where fitting class labels produces a valid decision boundary. Conversely, recovering the decision boundary cannot, by itself, determine the other level sets or the numerical scores, or separate two correlated ground-truth conditions. These distinctions are taken into consideration when assessing the human results.

%% file: sections/ai_methods.tex
\subsection{LLM interpretation from trained weights}
\label{sec:ai-methods}

The LLM used for the AI approach is GPT 6.1 sol ultra, with access to tools for writing and running numerical code. The LLM had access to a model's trained weights and the activation functions of the hidden layers. Layer sizes were inferred from the tensors. The LLM was not given access to the training data, ground-truth equations or any paper describing the methodology followed by the human approach. It was also not explicitly told that S denoted classifiers and U denoted unsupervised embedding models. S and U served only as identifiers for the various experiments. Thus, the LLM had to decide which inputs to evaluate and which mathematical properties were useful to distinguish a candidate interpretation from another. Figure~\ref{fig:prompt} shows the main prompt, consolidated with clarifications on the activation functions and the deformation.

\input{sections/prompt}

The LLM analysis alternated between hypotheses and numerical tests.
The patterns found in the network's weights suggested coordinates or mathematical operations. The evaluations of the reconstructed network provided evidence helping the LLM decide on whether to keep, refine or reject the coordinates or mathematical operations. There was no fixed search algorithm or common computational budget to use. The main steps followed by the LLM are described below, as they explain how the symbolic
interpretations were obtained and why some were incomplete.

\subsubsection{Reconstructing the network}

The first step was to convert the trained network's tensors into a function that could be evaluated for any chosen input. This meant identifying the fully connected layers, their order, the convention for storing each weight matrix (Keras and PyTorch use different conventions) and the activation functions between the layers. Once the reconstructed network was set up, input gradients were calculated analytically and verified against finite differences in several of the experiments.

Hidden layers use ELU activations for S experiments and ReLU for U experiments. This affects what the LLM can infer from the weights. The negative branch of ELU, $e^{z}-1$, introduces exponential curvature~\citep{clevert2016elu}, while ReLU, max$(0, z)$, results in piecewise linear networks. The LLM analyzed the final pre-activation, the logit, as it was not informed about the output activation of the classifiers. To do that, it used the zero level set of the logit as a reference and once the sigmoid output was provided, this level set corresponds to a probability of 0.5, i.e., the decision boundary. During evaluation, dropout was disabled.

\subsubsection{Recognizing candidate mathematical structure}

The LLM examined the norms of individual columns of the first layer's weight matrix for each input, how they correlate, their signs, the biases, and the matrix's singular vectors to discover combinations of input variables that might organize the computation. Such observations were useful for suggesting candidate equations, but had to be tested on the network function before being given a mathematical meaning. The following examples illustrate how a finding in the weights or the geometry of the function led to a candidate expression and a test:

\begin{enumerate}
\item \textbf{Curvature from ELU units with output weights of both signs (S01):} Due to ELU's linear and exponential branches, hidden units acting along related input directions and having output weights with opposite signs can result in a curved response. The LLM investigated these units and proposed a quadratic feature, a weighted sum of two squared inputs. To test the relative weighting of the two squared inputs, the LLM compared gradient directions and moved the inputs along an ellipse.

\item \textbf{Nearly parallel weight vectors of the first layer (S02):}
The LLM found rows of the first-layer weight matrix to be nearly aligned, which suggested a dependence mainly on one linear combination of the inputs. Once the LLM proposed such a combination, it tested it by moving the inputs perpendicular to it and by replacing the first layer's weight matrix by a low-rank approximation. The small impact of these changes supported a single effective coordinate. The remaining effect of these changes on the output showed that other directions might also be relevant.

\item \textbf{Opposite contributions from pairs of inputs (S06):} The LLM considered pairs of inputs for which changing each of the pair's inputs resulted in changes in opposite directions in the output, suggesting differences such as $x_3-x_4$. This was tested by changing both inputs by the same amount, which should leave the output unchanged.

\item \textbf{A small singular value with a non-negligible effect on the output (S06):} In a singular value decomposition of the first layer's weight matrix, a singular direction with a small singular value could still influence the output through the network's subsequent layers. The LLM removed this singular direction in a test to compare how much the output was affected, finding that the direction could not be discarded. Therefore, a proposed dimensionality reduction should be tested on the full network and not just on the singular values of its first layer.

\item \textbf{Reaching the trace through diagonal entries (U03):} The LLM found that the first-layer weights were similar for several inputs, thus suggesting that their sum was the relevant quantity to consider. It then interpreted the nine inputs as a $3\times3$ matrix, with the inputs corresponding to similar weights on its diagonal, making its trace a natural candidate. The LLM tested this by redistributing the diagonal entries while keeping their sum fixed and by changing the off-diagonal entries, so that it can determine whether the trace explained the response better than other matrix invariants or individual entries.

\item \textbf{Fitting ellipses (U09):} An oval-shaped level set of the output in the $(x,v)$ plane initially suggested the energy of a simple harmonic oscillator (one with a quadratic potential). However, once the LLM fitted ellipses to different level sets, it found that they were not scaled copies of each other, indicating that a single quadratic expression cannot describe them all. The LLM then used the network's gradients, testing whether they were parallel to $(\cos x, v)$, the gradient of an oscillator's energy $v^2/2+\sin x$, and whether the output remained constant along the curves of constant $v^2/2+\sin x$. These tests supported a sine-dependent energy, leading the LLM to revise its original interpretation.

\end{enumerate}

To test a proposed dimensionality reduction, the LLM used the singular value decomposition $W_1=U\Sigma V^{\top}$ of the first-layer weight matrix. This produced candidate coordinates $V_k^{\top}x$, where $V_k$ is the matrix holding the $k$ leading right singular vectors. Thus, the reduced first layer became $W_1V_kV_k^{\top}$, where $V_kV_k^{\top}$ projects the input onto the $k$-dimensional subspace spanned by the vectors in $V_k$. Whenever the effective input directions were affected by which hidden units were active, local input Jacobians provided a complementary approach.

The LLM also examined the impact of later layers, tracing promising coordinates through them. Within a region of a fixed ReLU activation pattern, successive affine layers could be combined into a single affine map. Moreover, curved responses could be explained by the negative branch of an ELU activation, $e^{z}-1$. In S08, grouping hidden units with mostly negative or positive output weights decomposed the score into terms lowering the score and a remaining term, respectively. This gave insight into how groups of neurons affected the score, without turning properties of these groups into necessary and sufficient conditions for classification or leading to a closed-form scientific quantity.

\subsubsection{Proposing and testing symbolic expressions}

The LLM investigated symmetries and compared candidates using a variety of approaches, such as scanning along the coordinate axes and diagonals, considering low-dimensional slices, or numerically tracing level sets. Level sets changing shape suggested a departure from a quadratic potential, a response that was even in a variable suggested its square, and a shifted extremum suggested an offset to the center. Using arguments like these, the LLM was led to polynomial, exponential, and periodic candidates, as well as invariants, but these arguments still left room for ambiguity. As an example in U10, an offset quadratic does not imply the extra exponential potential.

The LLM used two ways to test candidate features. The first was to check the gradient relation, Eq.~\ref{eq:chainrule}, for candidates it proposed. It did not run symbolic regression. The second was to change inputs while keeping the proposed quantity fixed. Changes of this nature included redistributing the diagonal entries of a matrix using a fixed trace, rotating vectors without changing their length, or moving along a constant-energy curve. If the network depends only on a quantity that is invariant under these changes, they should not change the output, up to approximation error. In several of its tests, the LLM compared the network's response to such changes with its response to random displacements whose Euclidean length is the same as that of these changes. Matching the lengths of the random displacements to those of the other transformations controls their size, but the displaced inputs might still lie outside the original input distribution.

The use of counterexamples also proved to be particularly beneficial for testing strong claims. If two different inputs correspond to the same value for a proposed feature but, when tested, produce clearly different outputs, the network cannot be an exact function of that feature. Nevertheless, the proposed equation might still hold approximately in a smaller region. In a similar vein, a formula matching the decision boundary does not necessarily hold for the score away from the boundary. Because the LLM did not have information on the input domain, it chose its own test inputs, with some lying outside of the original domain. Therefore, a distinction is made between mismatches that occur due to the inputs being out of distribution and errors that take place within the original domain.

%% file: sections/prompt.tex
\begin{figure}[tbp]
\centering
\begingroup\setlength{\fboxsep}{9pt}\setlength{\fboxrule}{0.5pt}
\fcolorbox{black!25}{blue!3}{%
\begin{minipage}{\dimexpr\textwidth-2\fboxsep-2\fboxrule\relax}
\small\raggedright
``In the following we will explore whether you are able to interpret what a neural network does simply from looking at the weights of a neural network. Please examine the weights and figure out what the data looks like, the architecture, and what the learned function is. You can assume that the activation functions between the hidden layers are all ELU for S experiments and ReLU for U experiments. Assume that the final output can be a deformed equation of a human readable function, so direct fitting will not work.''
\end{minipage}}
\endgroup
\caption{LLM prompt for the central task. Additional information on activation functions and deformation clarifications were provided in follow-up prompts, merged in the prompt shown here. Each experiment had its own folder, whose name included S or U as an identifier. The LLM was not told explicitly that S and U were classifiers and embedding models. The requested interpretation concerns a human-readable quantity describing the output, up to an unknown scalar deformation.}
\label{fig:prompt}
\end{figure}

%% file: sections/experiments.tex
\section{Experiments and results}
\label{sec:experiments}

\subsection{Datasets and neural networks}
In this section we compare the results of the human and AI-based interpretations analyses. We study eight supervised classification models, denoted S01--S08, followed by twelve unsupervised scalar embedding models, denoted U01--U12. The supervised tasks are taken from \citep{wetzel2024classifier}, and the unsupervised tasks are from \citep{wetzelPatelLatent}. In appendix~\ref{app:experiments} we describe all twenty tasks in detail including their context, the input variables, the architectures, and the training procedures.

The supervised models are classifiers tasked with distinguishing between two classes. In experiments S01--S07, the data is separated by a single non-linear decision boundary. Experiments S07 and S08 have multiple features on which a decision can be based. The network architectures have two hidden layers of width 1000 with ELU activation functions and a sigmoid output activation function. For human interpretation, the final sigmoid function is discarded before the latent concept is examined.

The unsupervised models are Siamese neural networks that learn embeddings from relations between inputs. Positive pairs are connected by a symmetry transformation or a dynamical trajectory determined by time evolution. A shared scalar encoder is trained with a triplet-margin objective~\citep{schroff2015facenet}. It has been shown that such neural networks attempt to learn symmetry invariants and conserved quantities corresponding to the underlying system~\citep{wetzel2020siamese}. The encoder has three hidden layers of width 256 with ReLU activations and one linear output. 

The tables~\ref{tab:S} and~\ref{tab:U} contain the main results of our study.

\subsection{Interpretation Evaluation}

The human baseline interpretation is a symbolic-gradient interpretation, where the candidate expressions are ranked using a Pareto front in terms of gradient alignment loss versus complexity. The most likely equations are found at the steepest drops along the Pareto front~\citep{wetzel2024classifier,wetzelPatelLatent}. We compare these expressions with the candidates identified by the LLM. An expression is confirmed to be correct if it can be related to the ground truth by a scalar transformation. 

We use a qualitative grading scheme to judge the proposed equations. Grade A denotes a correctly identified quantity or class-dividing criterion, allowing for relative coefficient errors of up to 5\%. B denotes coefficient errors above 5\% and up to 10\%, a strong approximation, or a good but incomplete recovery of the ground truth. C denotes substantial partial recovery that leaves out central parts of the ground truth. D is given if at least some correct statement is made about the ground truth. F indicates a complete failure.

\subsection{Supervised classification results}

Table~\ref{tab:S} compares all eight supervised binary classification tasks. Each experiment's equations are followed by a note stating what was recovered and the restrictions under which it is meaningful.

\input{tables/S_comparison}

The human symbolic gradient analysis successfully recovers the ground truth in experiments S01--S06. Many results need to be transformed via a scalar transformation into the ground truth. For example, S02 can be matched by squaring the recovered result, or in S06 the individual terms can be arranged to match the ground truth. All recoveries with numerical values satisfy the 5\% error limit. The symbolic gradient analysis can only propose scalar equations as solutions, as such we expect incomplete recoveries in S07 and S08. In both experiments the interpretation results correspond to the sum of the individual class boundaries. Both receive grade B because they merge the two tests without recovering their separate conditions. 

The LLM interpretation results are more varied with only four complete recoveries, which we discuss first. S01 yields the ellipse feature $x_1^2+2x_2^2$. The LLM found this by inspection of specific ELU channels and found how quadratic-like curvature can arise from linear and exponential activation branches, while gradient and ellipse-preserving tests support the relative coefficient two. The S02 result matches the ground truth closely and could be recovered by direct input weight inspection. On the negative input domain, squaring and rescaling them gives quadratic coefficients within 3.29\% and 3.22\% of the target. In S04, the LLM first identifies the combined feature $x_1-x_2$ and then the dividing relation $\exp(x_1-x_2)\approx1+3x_3$. Its coefficient differs from $\pi$ by 4.507\%, while the human coefficient 3.125 differs by 0.528\%. In S06, the LLM recovers the differences $x_3-x_4$ and $x_5-x_6$ and a geometry in which their squared magnitude competes with $x_1x_2$. On non-negative source inputs, this agrees with the ground truth decision boundary. 

Other classifiers only yield partial descriptions of the ground truth. S03 recovers dependence on $x_1$ and $x_2+x_3$ but fails in recovering the full equation. S05 recovers longitudinal and radial structure and a limited-region ellipsoid approximation, without recovering the exponential factor. The LLM's S07 total and contrast coordinates produce a useful approximation near equal inputs, but not the complete product sum. Its S08 result explains interacting penalty groups in the network while leaving their input functions dependent on learned neurons. The result is informative about computation but is not the closed-form feature. 

\subsection{Unsupervised embedding results}
Table~\ref{tab:U} compares the twelve unsupervised embedding tasks where a Siamese network learns scalar conserved quantities and symmetry invariants in its latent space.

\input{tables/U_comparison}

Let us first mention the human symbolic gradient results. Most experiments were successful in recovering the ground truth with some exceptions. In U07, the symbolic gradient result is the reciprocal of the desired quantity, which is still correct since it can be transformed into the original equation by a scalar transformation. U06 recovers only one of the ground truths, which we discuss later together with the LLM recovery. In U08, the human expression $v^2+\exp(x^2)$ agrees with $1+2H$ up to quartic order, where $H=v^2/2+x^2/2+x^4/4$. The first additional term appears at sixth order in $x$, so the expression provides a good approximation near the origin.

%%%%%

In U01, U03, U05, the LLM recovers the traces in the form of diagonal sums for the $2\times2$, $3\times3$, and $4\times4$ matrix since LLMs can easily identify sums of input variables from the weights.

In U02, the LLM appears to identify two matrix invariants, even though the trace was fixed in the experiments. For a $2\times2$ input matrix $A$, the LLM proposes $-(\det A+\operatorname{tr}A)/(\operatorname{tr}A+2)$. Here $\det A=A_{11}A_{22}-A_{12}A_{21}$ and $\operatorname{tr}A=A_{11}+A_{22}$. Since the trace is fixed to $\operatorname{tr}A=5$, the expression $-(\det A+5)/7$, becomes a shifted and scaled determinant. On this support, the ground truth and LLM formulas represent the same scientific quantity.

In U04, the LLM identifies the correct sum of principal minors as learned quantity. However, it appears that the calculation by the neural network on a mechanistic level is a formulation that is closer to the linear structure of perceptrons, which resemble weighted sums of inputs.

In U06 both $E\cdot B$ and $\|E\|^2-\|B\|^2$ are Lorentz invariants. The LLM identifies the dot-product pairing and also reports vector-length dependence. The length coordinates can express the second invariant, but the analysis does not explicitly identify that combination. On original training data points, the dot product between $E\cdot B$ and the neural network encoding shows an alignment of approximately 0.852 highlighting that the network has learned more than the single feature.

In the dynamical systems U07--U11, the LLM performs well in recovering either the ground truth or a good approximation.

In experiments U08 and U10 the LLM retrieves only an approximation of the true function for small numbers close to the origin. In contrast to the human symbolic gradient analysis, the LLM does not have access to the training data and the exact training manifolds. Neural network-learned functions only need to agree with the ground truth on the support. Hence, an LLM-based interpretation that does only see the neural network weights or architecture can yield an incorrect interpretation since it implicitly assumes a smaller support. U08 and U10 illustrate why agreement within a small region may leave the underlying function unresolved. In U08, the LLM clearly misses higher order contributions. For U10, the LLM's $3(x+1)^2+v^2$ identifies the displaced well and quadratic kinetic term, but replaces the asymmetric exponential potential by a quadratic approximation. Thus, it recovers useful features of the potential without recovering its full dependence on position.

Finally, in U12 the LLM correctly identifies the spacetime interval $t^2-x^2-y^2-z^2$.

\begin{figure}[p]
\centering
\includegraphics[width=\textwidth]{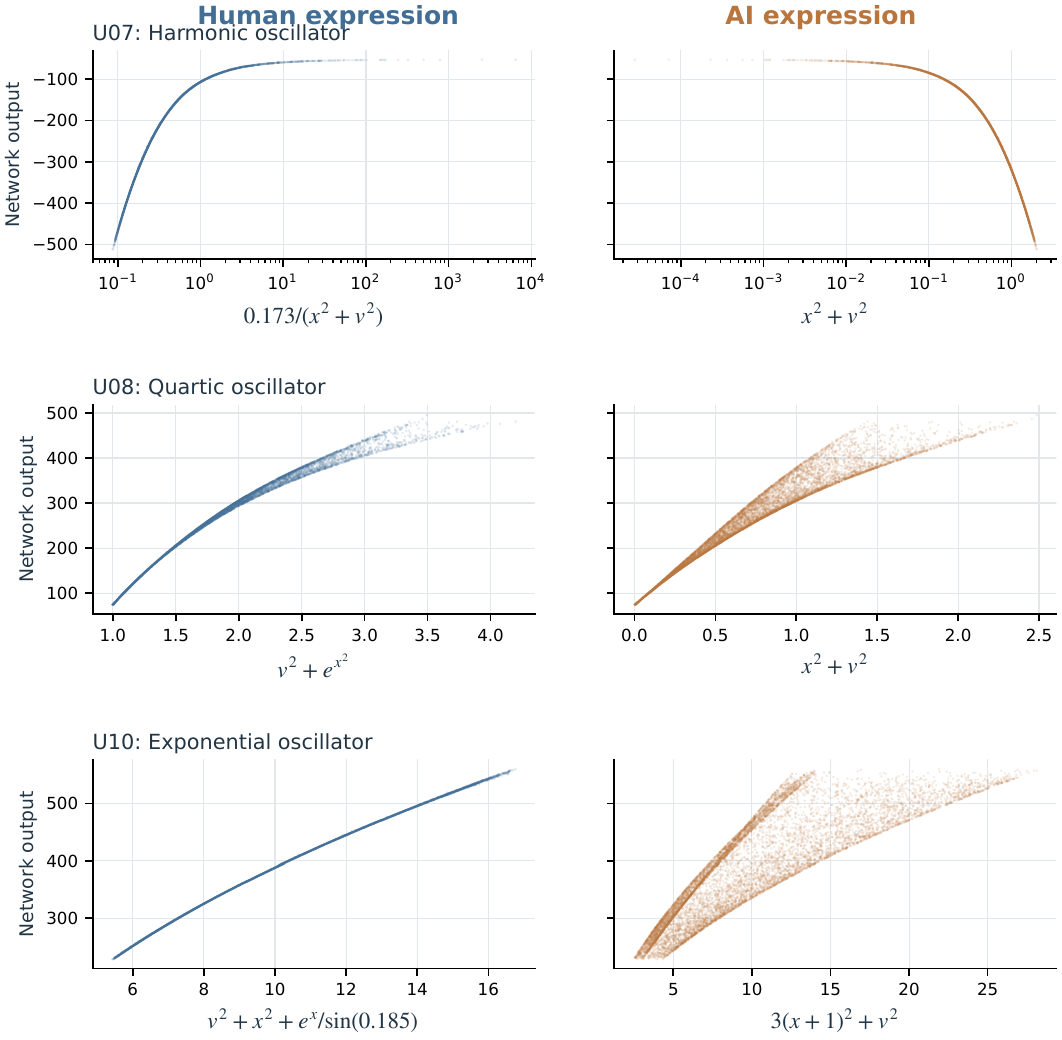}
\caption{Does the proposed equation capture the learned quantity? Saved network outputs are plotted against the human and AI expressions for U07, U08, and U10, using 10,000 original training data points per experiment. A narrow relationship supports a scalar encoding of the proposed quantity on these samples, whereas spread reveals unresolved dependence. U07 illustrates different encodings of harmonic energy; U08 and U10 compare strong or incomplete approximations. }
\label{fig:features}
\end{figure}

Figure~\ref{fig:features} shows a correlation plot between neural network-learned equation and human and AI interpretation. U07 shows that the embedding neuron is related by different scalar functions to the human and the AI expression. In U08 and U10 one can clearly see the errors of the interpretation for larger input values. This error is larger in LLM-based interpretations since it implicitly assumes a smaller support than the original training manifold.

\clearpage

%% file: tables/S_comparison.tex
\begingroup\fontsize{9}{11}\selectfont\setlength{\tabcolsep}{3pt}
\begin{longtable}{@{}p{.31\textwidth}p{.31\textwidth}p{.31\textwidth}@{}}
\caption{The supervised classification experiments. Ground truth gives the source class rules; comments state the scope of recovery.}\label{tab:S}\\
\multicolumn{3}{@{}l@{}}{\graded{A}{\mathrm{A}} correct\quad\graded{B}{\mathrm{B}} strong approximation / incomplete rule\quad\graded{C}{\mathrm{C}} partial\quad\graded{D}{\mathrm{D}} limited\quad\graded{F}{\mathrm{F}} incorrect}\\[8pt]
\toprule\textbf{Ground truth} & \textbf{Human result} & \textbf{AI result}\\\midrule
\endfirsthead
\multicolumn{3}{l}{\textit{Table \thetable\ continued}}\\
\toprule\textbf{Ground truth} & \textbf{Human result} & \textbf{AI result}\\\midrule
\endhead
\endfoot\endlastfoot
% EXPERIMENT S01
\multicolumn{3}{@{}l}{\rule{0pt}{15pt}\textbf{S01 --- Ellipse}}\\*[2pt]
\(\begin{gathered}x_1^2+2x_2^2>1\end{gathered}\) & \graded{A}{\begin{gathered}x_1^2+2x_2^2\end{gathered}} & \graded{A}{\begin{gathered}x_1^2+2x_2^2\end{gathered}}\\*[4pt]
\multicolumn{3}{@{}p{.97\textwidth}@{}}{Both recover the quadratic feature of the ellipse. ELU-channel and gradient tests support the relative coefficient two.}\\[5pt]\midrule
% EXPERIMENT S02
\multicolumn{3}{@{}l}{\rule{0pt}{15pt}\textbf{S02 --- Quadratic and ridge approximation}}\\*[2pt]
\(\begin{gathered}x_1^2+3x_1x_2+2x_2^2>5\end{gathered}\) & \graded{A}{\begin{gathered}-0.712x_1-x_2\end{gathered}} & \graded{A}{\begin{gathered}x_1+1.4063x_2\end{gathered}}\\*[4pt]
\multicolumn{3}{@{}p{.97\textwidth}@{}}{Inputs lie between $-2$ and 0, so each linear coordinate can be squared reversibly. Rescaled coefficient errors are $3.29\%$ human and $3.22\%$ AI; exact quadratic equivalence is not established.}\\[5pt]\midrule
% EXPERIMENT S03
\multicolumn{3}{@{}l}{\rule{0pt}{15pt}\textbf{S03 --- Square and sine}}\\*[2pt]
\(\begin{gathered}x_1^2+\sin(x_2+x_3)>1\end{gathered}\) & \graded{A}{\begin{gathered}x_1^2+\sin(x_2+x_3)\end{gathered}} & \graded{D}{\begin{gathered}F(x_1,x_2+x_3)\end{gathered}}\\*[4pt]
\multicolumn{3}{@{}p{.97\textwidth}@{}}{$F$ is unspecified. The AI identifies $x_2+x_3$, but misses both the square and sine; the human expression recovers them.}\\[5pt]\midrule
% EXPERIMENT S04
\multicolumn{3}{@{}l}{\rule{0pt}{15pt}\textbf{S04 --- Exponential difference}}\\*[2pt]
\(\begin{gathered}e^{x_1-x_2}-\pi x_3>1\end{gathered}\) & \graded{A}{\begin{gathered}e^{x_1-x_2}-3.125x_3\end{gathered}} & \graded{A}{\begin{gathered}e^{x_1-x_2}-3x_3\approx1\end{gathered}}\\*[4pt]
\multicolumn{3}{@{}p{.97\textwidth}@{}}{Coefficient errors against $\pi$ are $0.528\%$ human and $4.507\%$ AI.}\\[5pt]\midrule
% EXPERIMENT S05
\multicolumn{3}{@{}l}{\rule{0pt}{15pt}\textbf{S05 --- Gaussian-weighted coordinate}}\\*[2pt]
\(\begin{gathered}x_1e^{-(x_2^2+x_3^2)/2}>0.2\end{gathered}\) & \graded{A}{\begin{gathered}x_1e^{-0.479(x_2^2+x_3^2)}\end{gathered}} & \graded{C}{\begin{gathered}4(x_1-1)^2+x_2^2+x_3^2\approx2.7\end{gathered}}\\*[4pt]
\multicolumn{3}{@{}p{.97\textwidth}@{}}{The human exponential coefficient has $4.2\%$ error. The AI recovers a limited-region ellipsoid approximation and radial structure, but misses the exponential factor.}\\[5pt]\midrule
% EXPERIMENT S06
\multicolumn{3}{@{}l}{\rule{0pt}{15pt}\textbf{S06 --- Product versus squared differences}}\\*[2pt]
\(\begin{gathered}\frac{x_1x_2}{(x_3-x_4)^2+(x_5-x_6)^2}>1\end{gathered}\) & \graded{A}{\begin{gathered}x_1x_2-(x_3-x_4)^2\\[2pt]\quad-(x_5-x_6)^2\end{gathered}} & \graded{A}{\begin{gathered}x_1+x_2\geq0\\[2pt]x_1x_2\geq(x_3-x_4)^2\\[2pt]\quad+(x_5-x_6)^2\end{gathered}}\\*[4pt]
\multicolumn{3}{@{}p{.97\textwidth}@{}}{Inputs are non-negative. The human rule can be transformed into the ground truth using a threshold of 0. AI recovers additional information about the limits of the input data.}\\[5pt]\midrule
% EXPERIMENT S07
\multicolumn{3}{@{}l}{\rule{0pt}{15pt}\textbf{S07 --- Two product conditions}}\\*[2pt]
\(\begin{gathered}x_1x_2>1,\quad x_3x_4>1\\[2pt]\mathrm{vs.}\quad x_1x_2<1,\quad x_3x_4<1\\[2pt]\mathrm{mixed\ cases\ excluded}\end{gathered}\) & \graded{B}{\begin{gathered}x_1x_2+x_3x_4\end{gathered}} & \graded{C}{\begin{gathered}x_1+x_2+x_3+x_4\\[2pt]\simeq4+\frac{(x_1-x_2)^2+(x_3-x_4)^2}{4}\end{gathered}}\\*[4pt]
\multicolumn{3}{@{}p{.97\textwidth}@{}}{The human sum exactly separates retained classes, but receives B for not recovering both generating conditions. The LLM understands the pairing of certain variables. By evaluating the squares, it even finds the correct products. But the AI result contains too many contributions that are different from the ground truth.}\\[5pt]\midrule
% EXPERIMENT S08
\multicolumn{3}{@{}l}{\rule{0pt}{15pt}\textbf{S08 --- Product and sine conditions}}\\*[2pt]
\(\begin{gathered}x_1x_2+x_3>2\\[2pt]\mathrm{and}\quad\sin(x_2x_3)>0.5\\[2pt]\mathrm{versus}\\[2pt]x_1x_2+x_3<2\\[2pt]\mathrm{and}\quad\sin(x_2x_3)<0.5\\[2pt]\mathrm{mixed\ cases\ excluded}\end{gathered}\) & \graded{B}{\begin{gathered}x_1x_2+x_3+\sin(x_2x_3)\end{gathered}} & \graded{F}{\begin{gathered}q=73.3718-\sum_{k=1}^4P_k+r_+\\[2pt]P_k=P_k(x_1,x_2,x_3)\\[2pt]r_+=r_+(x_1,x_2,x_3)\end{gathered}}\\*[4pt]
\multicolumn{3}{@{}p{.97\textwidth}@{}}{Human recovery reflects incomplete two-condition recovery despite exact retained-class separation. The LLM correctly identifies that the ground truth is governed by multiple features. $q$ is the preactivation score. $P_k\geq0$ are four learned penalty-group functions; $r_+$ collects positive-coefficient channels and may have either sign. None of them yield any meaningful information.}\\[5pt]\midrule
\end{longtable}\endgroup

%% file: tables/U_comparison.tex
\begingroup\fontsize{9}{11}\selectfont\setlength{\tabcolsep}{3pt}
\begin{longtable}{@{}p{.31\textwidth}p{.31\textwidth}p{.31\textwidth}@{}}
\caption{The unsupervised embedding experiments. Ground truth gives the invariant or conserved quantity and relevant source restrictions. Different scalar encodings can represent the same feature.}\label{tab:U}\\
\multicolumn{3}{@{}l@{}}{\graded{A}{\mathrm{A}} correct\quad\graded{B}{\mathrm{B}} strong approximation / incomplete rule\quad\graded{C}{\mathrm{C}} partial\quad\graded{D}{\mathrm{D}} limited\quad\graded{F}{\mathrm{F}} incorrect}\\[8pt]
\toprule\textbf{Ground truth} & \textbf{Human result} & \textbf{AI result}\\\midrule
\endfirsthead
\multicolumn{3}{l}{\textit{Table \thetable\ continued}}\\
\toprule\textbf{Ground truth} & \textbf{Human result} & \textbf{AI result}\\\midrule
\endhead
\endfoot\endlastfoot
% EXPERIMENT U01
\multicolumn{3}{@{}l}{\rule{0pt}{17pt}\textbf{U01 --- Trace of a 2 by 2 matrix}}\\*[3pt]
\(\begin{gathered}A_{11}+A_{22}\end{gathered}\) & \graded{A}{\begin{gathered}-A_{11}-A_{22}-0.677\end{gathered}} & \graded{A}{\begin{gathered}A_{11}+A_{22}\end{gathered}}\\*[5pt]
\multicolumn{3}{@{}p{.97\textwidth}@{}}{$A_{ij}$ are matrix entries. Both recover trace, allowing a sign and offset; off-diagonal and trace-preserving tests support the interpretation.}\\[7pt]\midrule
% EXPERIMENT U02
\multicolumn{3}{@{}l}{\rule{0pt}{17pt}\textbf{U02 --- Determinant on a fixed-trace family}}\\*[3pt]
\(\begin{gathered}\det A=A_{11}A_{22}-A_{12}A_{21}\\[2pt]\operatorname{tr}A=A_{11}+A_{22}=5\end{gathered}\) & \graded{A}{\begin{gathered}-\det A\\[2pt]=-A_{11}A_{22}+A_{12}A_{21}\end{gathered}} & \graded{A}{\begin{gathered}-\frac{\det A+\operatorname{tr}A}{\operatorname{tr}A+2}\\[2pt]=-\frac{\det A+5}{7}\end{gathered}}\\*[5pt]
\multicolumn{3}{@{}p{.97\textwidth}@{}}{$A$ is a $2\times2$ matrix with $\operatorname{tr}A=5$. The AI expression reduces to a shifted, rescaled determinant on this family. Extensions to other matrices differ.}\\[7pt]\midrule
% EXPERIMENT U03
\multicolumn{3}{@{}l}{\rule{0pt}{17pt}\textbf{U03 --- Trace of a 3 by 3 matrix}}\\*[3pt]
\(\begin{gathered}A_{11}+A_{22}+A_{33}\end{gathered}\) & \graded{A}{\begin{gathered}A_{11}+A_{22}+A_{33}\end{gathered}} & \graded{A}{\begin{gathered}A_{11}+A_{22}+A_{33}\end{gathered}}\\*[5pt]
\multicolumn{3}{@{}p{.97\textwidth}@{}}{Both recover trace. Tests redistribute diagonal entries at fixed sum and vary off-diagonal entries; competing determinant interpretations are not supported.}\\[7pt]\midrule
% EXPERIMENT U04
\multicolumn{3}{@{}l}{\rule{0pt}{17pt}\textbf{U04 --- Skew-symmetric matrix magnitude}}\\*[3pt]
\(\begin{gathered}I=\sum_{1\leq i<j\leq3}A_{ij}^2\\[2pt]A_{ji}=-A_{ij},\quad A_{ii}=0\end{gathered}\) & \graded{A}{\begin{gathered}\sum_{i<j}A_{ij}A_{ji}=-I\end{gathered}} & \graded{A}{\begin{gathered}\sqrt{Q}\\[2pt]Q=\frac{1}{2}\sum_{i<j}(A_{ij}+A_{ji})^2\\[2pt]\quad+\sum_{i<j}(A_{ij}-A_{ji})^2\end{gathered}}\\*[5pt]
\multicolumn{3}{@{}p{.97\textwidth}@{}}{Inputs are skew-symmetric: $A_{ji}=-A_{ij}$, $A_{ii}=0$. On this family the human expression is $-I$ and the AI expression is $2\sqrt I$, since $Q=4I$.}\\[7pt]\midrule
% EXPERIMENT U05
\multicolumn{3}{@{}l}{\rule{0pt}{17pt}\textbf{U05 --- Trace of a 4 by 4 matrix}}\\*[3pt]
\(\begin{gathered}A_{11}+A_{22}+A_{33}+A_{44}\end{gathered}\) & \graded{A}{\begin{gathered}A_{11}+A_{22}+A_{33}+A_{44}\end{gathered}} & \graded{A}{\begin{gathered}A_{11}+A_{22}+A_{33}+A_{44}\end{gathered}}\\*[5pt]
\multicolumn{3}{@{}p{.97\textwidth}@{}}{Both recover trace. $A_{ij}$ denotes row $i$, column $j$; gradient and trace-preserving tests support the diagonal sum.}\\[7pt]\midrule
% EXPERIMENT U06
\multicolumn{3}{@{}l}{\rule{0pt}{17pt}\textbf{U06 --- Electromagnetic invariants}}\\*[3pt]
\(\begin{gathered}E\cdot B\\[2pt]\|E\|^2-\|B\|^2\\[2pt]\mathrm{or\ a\ valid\ combination}\end{gathered}\) & \graded{B}{\begin{gathered}E\cdot B\end{gathered}} & \graded{B}{\begin{gathered}E\cdot B\end{gathered}}\\*[5pt]
\multicolumn{3}{@{}p{.97\textwidth}@{}}{$E,B$ are three-component fields. Both identify the valid invariant $E\cdot B$, but receive B for incomplete recovery of the learned dependence. Additional vector-length dependence remains unresolved; the AI's normalized-dot representative is not itself an equivalent Lorentz invariant.}\\[7pt]\midrule
% EXPERIMENT U07
\multicolumn{3}{@{}l}{\rule{0pt}{17pt}\textbf{U07 --- Harmonic oscillator}}\\*[3pt]
\(\begin{gathered}H=\frac{x^2+v^2}{2}\end{gathered}\) & \graded{A}{\begin{gathered}\frac{0.173}{x^2+v^2}\end{gathered}} & \graded{A}{\begin{gathered}x^2+v^2\end{gathered}}\\*[5pt]
\multicolumn{3}{@{}p{.97\textwidth}@{}}{$x$ is position, $v$ velocity, and $H$ energy. Away from zero, squared radius and its reciprocal are equivalent under a reversible scalar deformation.}\\[7pt]\midrule
% EXPERIMENT U08
\multicolumn{3}{@{}l}{\rule{0pt}{17pt}\textbf{U08 --- Quartic oscillator}}\\*[3pt]
\(\begin{gathered}H=\frac{v^2}{2}+\frac{x^2}{2}+\frac{x^4}{4}\end{gathered}\) & \graded{B}{\begin{gathered}v^2+e^{x^2}\end{gathered}} & \graded{C}{\begin{gathered}x^2+v^2\end{gathered}}\\*[5pt]
\multicolumn{3}{@{}p{.97\textwidth}@{}}{The human expression agrees with $1+2H$ through quartic order (B). The AI identifies radial structure but misses the $x^4$ contribution (C).}\\[7pt]\midrule
% EXPERIMENT U09
\multicolumn{3}{@{}l}{\rule{0pt}{17pt}\textbf{U09 --- Sine oscillator}}\\*[3pt]
\(\begin{gathered}H=\frac{v^2}{2}+\sin x\end{gathered}\) & \graded{A}{\begin{gathered}-v^2-2\sin x\end{gathered}} & \graded{A}{\begin{gathered}\frac{v^2}{2}+\sin x\end{gathered}}\\*[5pt]
\multicolumn{3}{@{}p{.97\textwidth}@{}}{The human expression is $-2H$. The AI revised an initial oval fit to sine-dependent energy using gradient normals and constant-energy curves.}\\[7pt]\midrule
% EXPERIMENT U10
\multicolumn{3}{@{}l}{\rule{0pt}{17pt}\textbf{U10 --- Exponential oscillator}}\\*[3pt]
\(\begin{gathered}H=\frac{v^2+x^2}{2}+e^{x+1}\end{gathered}\) & \graded{A}{\begin{gathered}v^2+x^2+\frac{e^x}{\sin c}\\[2pt]c=0.185\end{gathered}} & \graded{C}{\begin{gathered}3(x+1)^2+v^2\end{gathered}}\\*[5pt]
\multicolumn{3}{@{}p{.97\textwidth}@{}}{The printed $c=0.185$ gives about $0.004\%$ exponential-coefficient error. The AI locates the shifted well but replaces its exponential asymmetry with a quadratic bowl.}\\[7pt]\midrule
% EXPERIMENT U11
\multicolumn{3}{@{}l}{\rule{0pt}{17pt}\textbf{U11 --- Angular momentum}}\\*[3pt]
\(\begin{gathered}x_1v_2-x_2v_1\end{gathered}\) & \graded{A}{\begin{gathered}x_1v_2-x_2v_1\end{gathered}} & \graded{A}{\begin{gathered}x_1v_2-x_2v_1\end{gathered}}\\*[5pt]
\multicolumn{3}{@{}p{.97\textwidth}@{}}{$(x_1,x_2)$ is position and $(v_1,v_2)$ velocity. Both recover signed angular momentum per unit mass, supported by constant-feature tests.}\\[7pt]\midrule
% EXPERIMENT U12
\multicolumn{3}{@{}l}{\rule{0pt}{17pt}\textbf{U12 --- Spacetime interval}}\\*[3pt]
\(\begin{gathered}t^2-x^2-y^2-z^2\end{gathered}\) & \graded{A}{\begin{gathered}t^2-x^2-y^2-z^2\end{gathered}} & \graded{A}{\begin{gathered}t^2-x^2-y^2-z^2\end{gathered}}\\*[5pt]
\multicolumn{3}{@{}p{.97\textwidth}@{}}{$t$ is time and $(x,y,z)$ spatial coordinates. Both identify the interval; gradient, rotation, and boost tests support it on the assessed region.}\\[7pt]\midrule
\end{longtable}\endgroup

%% file: sections/discussion.tex
\section{Discussion}
\label{sec:discussion}

The 20 experiments demonstrate that LLMs, equipped with tools for numerical computation, can identify symbolic features from only the weights and activation functions of trained neural networks. In our cases the recovered expressions include human-readable geometric expressions of classifiers and quantities related to matrix traces and determinants, the dot product, energies, and the spacetime interval. 

An important distinction between the human and LLM-based examination is the information that was available. The LLM side received the weights of the trained network and information about the activation functions, while it had to generate any inputs it used. The human approach had access to the original training data.

\subsection{Scientific meaning and numerical encoding}

An important observation is that a correct interpretation need not reproduce the numerical output of a neuron. This is because, for $f(x)=\phi\bigl(h(x)\bigr)$ with $\phi$ being a monotonic, invertible transformation, $f(x)$ contains the same information content as $h(x)$, even though numerically they might differ. For example, the radius $r$ and $r^2$ order points the same way, since $r\geq0$. When deciding whether two expressions represent the same underlying concept, it is pivotal to allow equality up to such transformations. Moreover, similar coefficients do not automatically imply equivalence. For example, in S02, the recovered ridge functions, which depend on a single linear combination of the inputs, are lower-rank approximations to the ground truth.

For classifiers, agreement on every level set is a stronger statement than agreement on the decision boundary. In S04, the LLM provides a local description of the boundary, but not a global equation for the score. In S06, the human and LLM recoveries describe the same boundary, but only on a non-negative input domain. Neither is shown to describe the score itself. In S07 and S08, the sums identified by the human analysis provide an exact decision boundary for the used samples, as the data generation keeps only samples where the two original labels are in agreement. Nevertheless, the ground truth is recovered incompletely, something which is reflected in their B grades. This is due to this missing structure rather than to an error on the samples used. They also do not imply an error on the excluded input domain.

The input domain is as important for the unsupervised embedding models as it is for the classifiers. In U02, all matrices in the input domain result in the same trace, so the human and LLM analyses describe the same feature on that domain, even though they may disagree outside it. In U06, a different limitation shows up. Both analyses identify the quantity $E\cdot B$, a Lorentz invariant, but part of the learned dependence remains unexplained. These two components contribute to their B grades. Identifying the dot product does not explain the full output, nor does it validate the LLM's proposed normalization. These cases illustrate why an interpretation must state how much of the output it explains and the input domain on which it holds.

\subsection{Partial recovery and complementary evidence}

When the exact scientific equation is not found, a mechanistic description can still be insightful. One example is S07, where the LLM finds a local approximation of the decision boundary and finds the relevant features to be sum and difference coordinates. Even though they are incomplete, such explanations still describe potentially useful information about the system of interest and the way the prediction is computed. Similar distinctions are found in automated neuron explanation~\citep{bills2023neurons}. There, a description of a neuron's behavior does not necessarily pinpoint its corresponding mechanism.

Even though patterns in the weight matrices clearly helped the LLM in proposing coordinates, they have been shown to also be misleading. In S01, the curved response was explained by the ELU branches~\citep{clevert2016elu} and the output weights of both signs. In S06, however, the aforementioned direction with a small singular value still had a non-negligible effect on the output. This means that a proposed interpretation needs to be tested on the full network's function.

The unsupervised embedding models whose interpretations remain incomplete show that simply recognizing the shape of the level set, such as an ellipse, might be insufficient. This is because different functions can have similar Taylor expansions near a point. For the ellipse example, it can describe a limited region but fail to match the ground truth on the full domain. In U08, the human approach reaches agreement with the quartic energy up to fourth order, while the LLM misses the term of quartic order. In U10, the LLM reaches a partial interpretation by locating the minimum of the potential, but fails to recover its exponential asymmetry. In contrast, in U09, the LLM successfully revises its fit from an ellipse to a sinusoidal energy dependence.

%% file: sections/conclusion.tex
\section{Conclusions}
\label{sec:conclusion}

In this work, we provide a comparison between the symbolic interpretations obtained in human studies with those obtained using GPT~6.1 sol ultra with access to computational tools. We did so by considering eight supervised classifiers and twelve unsupervised embedding models. Although the LLM was not given the original samples during the interpretation process, it was able to recover several of the ground truth mathematical features. These include mathematical expressions describing classifier decision boundaries, as well as matrix invariants and conserved physical quantities. Our results suggest that access to the trained weights and knowledge of the network activation functions are sufficient to recover meaningful mathematical features from a neural network.

In many experiments, the LLM results were only good local approximations, but missed important higher order contributions. The results in these cases could be improved by giving the LLM detailed information about the data manifold, such as the structure and ranges of the data, or by supplying the training data. 

While our LLM had access to Python coding tools, our results suggest that it would be worthwhile to combine the reasoning capabilities of large language models with existing symbolic search methods. While newer LLMs might choose to do this automatically, it can be implemented by a skill that reads the documentation of symbolic search tools like PySR and sets up editable Python code with the PySR library.

Since the writing of this manuscript, two new generations of LLMs were already made available to the public. Our results thus reflect the model available at the moment of publication and it should be assumed that newer models might be even more capable of recovering the ground truth equations by inspecting the weights and biases of trained neural networks.

In the future we expect LLMs to become much more powerful in understanding the weights of neural networks. Eventually they might surpass every other method and even include any other known human method in their discovery pipeline. This might lead to many insights from trained neural networks in quantitative domains and natural sciences.

%% file: sections/appendix_supervised.tex
\subsection{Supervised classification experiments}
\label{app:supervised}

The eight supervised "S" experiments are synthetic binary classification problems taken from~\citep{wetzel2024classifier} with inputs $\mathbf{x}=(x_1,\ldots,x_d)$. We assign no physical units nor physical interpretation to them. We use the same fully connected network architecture $d\rightarrow1000\rightarrow1000\rightarrow1$ for all eight experiments. Each hidden layer uses an ELU activation function followed by dropout with a probability of $0.2$. We also apply an $L^2$ regularization penalty of $10^{-4}$ to the weights and biases of each hidden layer. The final scalar output $f(\mathbf{x})$ is passed through a sigmoid function to obtain the classifier output. For the interpretation, however, we work directly with this scalar before applying the sigmoid, with dropout disabled during evaluation.

For training, we optimize the binary cross-entropy loss function using the Adam optimizer with batch sizes of 100. Following the original study, particularly the description of the training procedure and how convergence is achieved, we reduce the learning rate by a factor of two when the training loss stops improving and terminate the procedure when no further improvement is observed. The learning rate reduction and early stopping patience values are 20/40 epochs for experiments S01--S06 and 200/400 epochs for experiments S07--S08.

In our experiments, we generate 10,000 data points for each dataset. We assign a class by calculating the decision boundary after multiplying the generating function by a Gaussian random variable $\eta\sim\mathcal{N}(1,0.01^2)$. For experiments S07--S08, we apply 2 decision boundaries and keep only the examples for which the labels agree. This means that both datasets effectively contain fewer than 10,000 examples. The data is split into $80\%$ training and $20\%$ validation sets. 

\paragraph{S01: Elliptical quadratic.}
We sample the ordered input $(x_1,x_2)$ uniformly within $[-1,1)^2$. The positive class satisfies the inequality $x_1^2+2x_2^2>1$, which indicates that an ellipse separates it from the negative
region in the center. As shown, both variables are ordinary coordinates; the second coordinate, when squared, is weighted twice as heavily as the first. 

\paragraph{S02: Quadratic on a negative input domain.}
We sample the ordered input $(x_1,x_2)$ uniformly within the range $[-2,0)^2$. The positive label satisfies the inequality $x_1^2+3x_1x_2+2x_2^2>5$. The input range matters here. Both input variables are negative, and thus, a recovered linear feature with positive coefficients is always negative. Squaring and cross-multiplying the feature reverses the order of its values and the most negative values would become the largest. That makes the squared feature a reasonable candidate for comparison with the quadratic that generates the labels, though it can only approximate that quadratic. 

\paragraph{S03: Square and periodic sum.}
We define the three ordered coordinates $(x_1,x_2,x_3)$ to take values independently and uniformly within the range $[-2,0)$. The label is defined by the inequality $x_1^2+\sin(x_2+x_3)>1$. The first coordinate $x_1$ contributes quadratically in the above inequality, while the second coordinate $x_2$ and the third coordinate $x_3$ are summed up and contribute non-linearly through the sine of their sum. 

\paragraph{S04: Exponential difference.}
In this case, the input coordinates $(x_1,x_2,x_3)$ are uniformly distributed within the range $[-1,1)^3$. The positive class is defined by the inequality $e^{x_1-x_2}-\pi x_3>1$. The first two coordinates contribute through their exponentiated difference, contributing, thus, non-linearly while the third one contributes linearly. 

\paragraph{S05: Amplitude with Gaussian radial dependence.}
For $S05$, the input coordinates $(x_1,x_2,x_3)$ are not uniformly distributed. The coordinates $x_1\in[0,2)$ and $x_2,x_3\in[-2,2)$ are sampled independently. The coordinate $x_1$ is the non-negative amplitude, while the other two contribute to the squared radial distance in the Gaussian function. The positive class satisfies the inequality $x_1\exp[-(x_2^2+x_3^2)/2]>0.2$. This rule combines amplitude and radial Gaussian decay.

\paragraph{S06: Product-to-distance ratio.}
We sample the six coordinates $(x_1, x_2, \dots, x_6)$ uniformly within the interval $[0,2)^6$. The outcome of this experiment is the generating quantity $x_1x_2/[(x_3-x_4)^2+(x_5-x_6)^2]$, which is assigned to the positive class if it is larger than one. The first two coordinates contribute through their product, while the other four, in the form of the sum of squared differences, act as the denominator. For a non-zero denominator, the above condition takes the form $x_1x_2>(x_3-x_4)^2+(x_5-x_6)^2$. The inputs have non-negative values, and encountering a zero-valued denominator has zero probability under the ideal continuous sampler.

\paragraph{S07: Correlated product criteria.}
We generate the coordinates $(x_1,x_2,x_3,x_4)$ uniformly within the interval $[0,2)^4$ and form the following two margins: $m_1=x_1x_2-1$ and $m_2=x_3x_4-1$. Each of the above margins gets its own label, and the generator keeps a sample only if the two labels agree. In the noiseless case, a sample is positive if both products exceed the value of 1 and negative if both are at most 1. If we discard the mixed cases, it makes the two criteria correlated in the retained data. The sum $x_1x_2+x_3x_4$ separates these retained classes at two without recovering the two conditions separately.

\paragraph{S08: Correlated criteria with shared variables.}
We generate the coordinates $(x_1,x_2,x_3)$ uniformly within $[0,2)^3$ forming the margins $m_1=x_1x_2+x_3-2$ and $m_2=\sin(x_2x_3)-0.5$. Both margins include $x_2$ and $x_3$, and both labels need to agree for an input to be retained. In the noiseless case, a sample is positive if it satisfies both inequalities and negative if it satisfies neither, while the mixed cases are discarded. The combined quantity $x_1x_2+x_3+\sin(x_2x_3)$ separates the retained classes with a threshold of $2.5$. However, this separation does not necessarily imply that the network output can be represented exactly by this scalar quantity.

%% file: sections/appendix_unsupervised.tex
\subsection{Unsupervised embedding experiments}
\label{app:unsupervised}

The twelve unsupervised "U" experiments find scalar embeddings of the underlying data which correspond to conserved quantities and symmetry invariants~\citep{wetzelPatelLatent}. The embedding is facilitated through a Siamese architecture, where each embedding encoder $f$ has three hidden layers with 256 neurons each and one final scalar output neuron. Each hidden layer is followed by a ReLU activation, while the output layer is linear. Each training example is a triplet $(x_A,x_P,x_N)$. The positive sample $x_P$ is related to the anchor $x_A$ by a symmetry transformation or by an evolution along some trajectory, while the negative $x_N$ is sampled independently. The encoder $f$ is simultaneously applied to all data points within the triplet with shared weights.

The objective of the training procedure is to find embeddings that are close for anchor and positive, but separate the anchor from the negative. This objective can be formulated via the triplet loss:
\begin{equation}
 \mathcal{L}=\max\bigl\{d(f(x_A),f(x_P))-d(f(x_A),f(x_N))+1,\,0\bigr\}.
\end{equation}
To implement the above, we use PyTorch's \texttt{TripletMarginLoss} with the default Euclidean distance ($p=2$), a numerical stabilizer of $10^-6$, and mean reduction over the batch. We therefore work with the unsquared distance between the scalar embeddings. The invariant functions given below describe the underlying generating systems and are not used as regression labels during training.

For each dataset, we use 50,000 triplets for training, 5,000 for validation, and 10,000 for testing. We train the models using the Adam optimizer with an initial learning rate of $10^{-3}$, a weight decay of $10^{-4}$, and a batch size of 256. If the validation loss does not improve for ten consecutive epochs, the learning rate is reduced by a factor of 0.2 for U01--U05 and 0.5 for U06--U12. All models considered in our analysis were trained to convergence.

For matrix inputs, we retain all the entries by reading the matrix row by row, so that $x_{(i-1)n+j}=A_{ij}$ for an $n\times n$ matrix. Unless otherwise specified, we generate the anchor and negative matrices by independently sampling their entries from $[0,1)$. To obtain a positive sample, we randomly generate an invertible matrix $M$ and form the transformation $P=MAM^{-1}$. Note that the entries of the resulting matrix do not necessarily lie within the original sampling interval.

\paragraph{U01: trace of a $2\times2$ matrix.}
We consider four input coordinates, $(A_11,A_12,A_21,A_22)$. The anchor, negative, and transformation matrices are generated by sampling their entries independently from a uniform distribution. Although both the trace and the determinant are preserved under similarity transformations, the feature we identify for this encoder is the trace, $\operatorname{tr}A=A_{11}+A_{22}$.

\paragraph{U02: determinant at fixed trace.}
We use the same input ordering as in U01. We first sample the matrix entries uniformly from $[-10,10)$ and then shift both diagonal entries by the same amount so that $\operatorname{tr}A=5$. The same sampling procedure is used to generate the anchor, negative and transformation matrices. Since similarity transformations preserve the trace, which in this case is fixed, the determinant $\det A=A_{11}A_{22}-A_{12}A_{21}$ remains a varying invariant. Thus, all the generated inputs lie on the hyperplane $\operatorname{tr}(A) = 5$. 

\paragraph{U03: trace of a $3\times3$ matrix.}
We consider a general $3\times3$ matrix whose nine entries are taken row by row to form the input. We sample the anchor and negative matrices uniformly and obtain the positive samples through general similarity transformations. The feature we identify for this encoder is the trace of the matrix, $\operatorname{tr}A=A_{11}+A_{22}+A_{33}$.

\paragraph{U04: invariant of skew-symmetric matrices.}
We use all nine entries of the matrix as input to the encoder, keeping the row-major ordering. The matrices obey the condition $A^{\mathsf T}=-A$, with the three independent upper-triangular entries sampled from a standard normal distribution. The positive samples are obtained through the orthogonal similarity transformation $P=QAQ^{\mathsf T}$ with random $Q$. Hence, all three matrices in each triplet remain skew-symmetric. For this three-dimensional space of matrices, the sum of the principal minors takes the form $A_{12}^{2}+A_{13}^{2}+A_{23}^{2}$.

\paragraph{U05: trace of a $4\times4$ matrix.}

We use all sixteen entries of the $4\times4$ matrix as input, taking them row by row. The entries of the anchor, negative, and transformation matrices are sampled from a uniform distribution, and the positive samples are obtained through general similarity transformations. The feature we identify for this encoder is the trace of the matrix, $\operatorname{tr}A$, given by the sum of its four diagonal entries.

\paragraph{U06: electromagnetic-field invariants.}

We consider six input coordinates, $(E_1,E_2,E_3,$ $B_1,B_2,B_3)$, from which we construct an antisymmetric field tensor with $F_{0i}=E_i$, $F_{12}=-B_3$, $F_{13}=B_2$, and $F_{23}=-B_1$. To obtain the positive samples, we apply the transformation $LFL^{\mathsf T}$, where $L$ combines spatial rotations with a boost whose speed parameter is sampled from $[0,1)$. We sample the anchors within $[0,2)^6$ and the negatives within $[0,1)^6$. Both quantities, $\mathbf E\cdot\mathbf B$ and $\|\mathbf E\|^2-\|\mathbf B\|^2$, remain unchanged under these transformations. However, knowing these two invariants is not enough to determine which scalar combination of them is learned by the encoder.

For experiments U07--U11, we set the mass and the relevant coupling constants equal to one. We sample the initial states uniformly from $[0,1)^d$ and numerically integrate the trajectories over the time interval $[0,3]$ using 10,001 time points. To obtain the anchor and positive samples, we randomly select two points along the same trajectory. For U07--U10, we select the negative sample from a separately generated trajectory. In the one-dimensional systems, the state is represented by $(x,v)$, where the energy is given by $H=v^2/2+V(x)$. 

\paragraph{U07: harmonic oscillator.}
In this experiment the equations of motion are generated from a classical Hamiltonian $H=(v^2+x^2)/2$. They are $\dot x=v$ and $\dot v=-x$. The energy $H=(v^2+x^2)/2$ is conserved. 

\paragraph{U08: quartic oscillator.}
In the experiment U08, we consider the equation of motion corresponding to an anharmonic oscillator $H=v^2/2+x^2/2+x^4/4$. The equations are $\dot x=v$ and $\dot v=-(x+x^3)$. The energy $H=v^2/2+x^2/2+x^4/4$ remains constant along each trajectory. 

\paragraph{U09: sinusoidal potential.}
In experiment U09 we consider a periodic potential $H=v^2/2+\sin x$. Here $\dot x=v$, and the acceleration is given by $\dot v=-\cos x$, and the associated conserved energy by $H=v^2/2+\sin x$. Note that as the system evolves, the positions may take values outside the interval from which the initial positions were sampled. 

\paragraph{U10: exponential potential.}
We consider movement within an exponential potential  $H=v^2/2+x^2/2+\exp(x+1)$. $\dot x=v$, the acceleration is given by $\dot v=-(x+\exp(x+1))$. The energy expression is $H=v^2/2+x^2/2+\exp(x+1)$ and it is conserved along each trajectory.

\paragraph{U11: motion in a central potential.}
In experiment U11 we consider a two-dimensional central potential $H=v_1^2/2+v_2^2/2+V(r)$ with $r=\sqrt{x_1^2+x_2^2}$, and $V(r)=-1/r$. Hence $\dot{ \mathbf x} = \mathbf v$ and $\dot{\mathbf v}=-\mathbf x/r^3$. Both energy and planar angular momentum $L=x_1v_2-x_2v_1$ are conserved along each trajectory. In this case, the neural network only learns the angular momentum feature without contamination through the energy.

\paragraph{U12: spacetime interval.}
In U12 we consider four input spacetime coordinates, $(t,x,y,z)$, with speed of light set to one. We sample the anchors and negatives uniformly from $[0,1)^4$ and obtain the positive samples by applying random Lorentz transformations to the anchors. The quantity that remains invariant under these transformations is the spacetime interval $s^2=t^2-x^2-y^2-z^2$. Since we use proper orthochronous Lorentz transformations, timelike anchors remain future-directed, whereas the time coordinate $t$ of spacelike samples can become negative. Thus, although the initial coordinates are sampled from a non-negative interval, the coordinates of the transformed samples are not necessarily non-negative.

%% file: sections/appendix_B.tex
\label{app:B}

A generalization of the fixed-sign assumption of Section~\ref{sec:human-methods} is discussed by Wetzel and Patel ~\cite{wetzelPatelLatent}. There, the relative orientation of the gradients $G_i$ and $H_i$ may change from one input to another. Such cases may occur for nonmonotonic deformations, such as $\phi(u)=u^2$, whose derivative has opposite signs on either side of $u=0$. For such cases, when $f=h^2$ and $h$ takes both signs, no single global sign can align $\nabla f$ and $\nabla h$ everywhere. On the set $P$ of samples where both gradients are finite and non-zero, a sign-insensitive squared-cosine loss is

\begin{equation}
L_{\pm}(h)=\frac{1}{|P|}\sum_{x\in P}\left[1-\frac{\bigl(\nabla f(x)\cdot\nabla h(x)\bigr)^2}
{\lVert\nabla f(x)\rVert_2^2\,\lVert\nabla h(x)\rVert_2^2}\right].
\label{eq:sign_insensitive_loss}
\end{equation}
Squaring the cosine ensures that changes of orientation are not penalized. The human results in this work did not use this loss function and instead relied on Eq.~\ref{eq:human-gradient-loss}.

The interpretation is also affected by the distinction between this more general case and the fixed-sign class of Section~\ref{sec:human-methods}. A non-injective deformation on the range of $h$, such as $\phi(u)=u^2$ when $h$ takes both signs, can discard information about the original feature (such as the sign of $h$). Hence, the argument of Section~\ref{sec:human-methods} on retaining the same information does not automatically extend to this case. At inputs with vanishing gradient, the normalized direction is undefined, so these inputs are excluded from $P$ in Eq.~\ref{eq:sign_insensitive_loss} and must be treated separately. Away from these inputs, agreement of the gradient directions at the sampled inputs cannot by itself fix a single deformation over the whole domain $\mathcal{D}$, as already noted in Section~\ref{sec:human-methods}.